\documentclass[10pt,twocolumn,letterpaper]{article}

\usepackage[pagenumbers]{cvpr} %

\usepackage{lipsum}
\usepackage{amsmath}
\usepackage{amssymb}
\usepackage{mathtools}
\usepackage{amsthm}
\usepackage{microtype}
\usepackage{graphicx}
\usepackage{subcaption}
\usepackage{booktabs} %
\usepackage{multirow}    %
\usepackage{makecell}    %
\usepackage{array}       %
\usepackage{tikz}
\usepackage{algorithm}
\usepackage{algorithmic}
\usepackage{amsthm}
\usepackage{bbm}

\usepackage[most]{tcolorbox}   %

\definecolor{alertbg}{HTML}{FDF0EF}
\definecolor{alertframe}{HTML}{F2BFBB}
\definecolor{alertaccent}{HTML}{C62828}
\definecolor{alertbody}{HTML}{4A1514}

\newtcolorbox{riskbox}{
  enhanced,
  breakable=false,
  colback=alertbg,
  colframe=alertframe,
  boxrule=0.4pt,
  arc=3pt,
  sharp corners=west,
  left=32pt,                    %
  right=8pt, top=6pt, bottom=6pt,
  before skip=9pt, after skip=9pt,
  borderline west={3.5pt}{0pt}{alertaccent},
  fontupper=\normalsize\color{alertbody},
  overlay={
    \node[text=alertaccent,
          font=\fontsize{30}{30}\selectfont\bfseries\sffamily]
      at ([xshift=18pt]frame.west) {!};
  },
}

\definecolor{cautionbg}{HTML}{FFFBE6}
\definecolor{cautionframe}{HTML}{F2E1A0}
\definecolor{cautionaccent}{HTML}{D19A00}
\definecolor{cautionbody}{HTML}{4A3A0A}

\newtcolorbox{cautionbox}{
  enhanced,
  breakable=false,
  colback=cautionbg,
  colframe=cautionframe,
  boxrule=0.4pt,
  arc=3pt,
  sharp corners=west,
  left=32pt,
  right=8pt, top=6pt, bottom=6pt,
  before skip=9pt, after skip=9pt,
  borderline west={3.5pt}{0pt}{cautionaccent},
  fontupper=\normalsize\color{cautionbody},
  overlay={
    \node[text=cautionaccent,
          font=\fontsize{30}{30}\selectfont\bfseries\sffamily]
      at ([xshift=18pt]frame.west) {!};
  },
}

\definecolor{cvprblue}{rgb}{0.21,0.49,0.74}
\usepackage[pagebackref,breaklinks,colorlinks,allcolors=cvprblue]{hyperref}

\def\confName{CVPR}
\def\confYear{2027}

\title{Video and World Models Should Understand the Arrow of Time,\\ but Can Secretly Cheat with Compression Artifacts Instead}

\author{Jessica Bader$^{*,1,2}$
\ 
Mateusz Pach$^{*,1,2}$
\ 
Serge Belongie$^{3}$
\ 
Bartosz Zieli\'{n}ski$^{2,4}$
\ 
Dawid Rymarczyk$^{4,5}$\\[0.3em]
\normalsize
$^{1}$ 
Jagiellonian University, Doctoral School of Exact and Natural Sciences \\ 
\normalsize
$^{2}$ Jagiellonian University, Jagiellonian Center for Artificial Intelligence, $^{3}$ University
of Copenhagen \\
\normalsize
$^{4}$ 
Jagiellonian University, Faculty of Mathematics and Computer Science, $^{5}$ Ardigen SA
}

\begin{document}

\maketitle

\begingroup
\renewcommand{\thefootnote}{\fnsymbol{footnote}}
\footnotetext[1]{Denotes co-first authorship.}
\endgroup

\begin{abstract}

Telling whether a video plays forward or backward, the Arrow of Time (AoT), is a natural test of temporal understanding in video and world models. We revisit evaluations of AoT and reveal that asymmetric video codec artifacts persist in videos and their embeddings, providing shortcuts to solving the AoT. To investigate reliance on these cues, we introduce two complementary approaches: COCOCHAOS measures sensitivity to video codec information, and AoT Codec-Free evaluates performance when video codec cues are unavailable. Using two common evaluation paradigms, probing and violation of expectation, we find that AoT assessment is sensitive to video codec artifacts, suggesting that some performance previously attributed to semantic AoT understanding may instead arise from video codec shortcuts. 
Code is available at \href{https://github.com/gmum/aot-cheat}{https://github.com/gmum/aot-cheat}.

\end{abstract}    
\section{Introduction}
\label{sec:intro}
\begin{figure}[t]
\centering
\includegraphics[width=0.47\textwidth]
{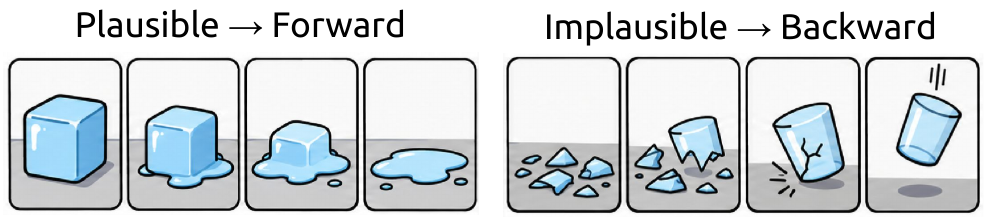}
\vspace{-5px}
\caption{
Understanding the AoT reveals how models understand physical processes and temporal dynamics, from melting (left) to the consequences of actions (right). The task involves distinguishing forward-played videos from their reversed counterparts.
}
\label{fig:sec1_aot}
\vspace{-12px}
\end{figure}

Video and world models promise systems that understand how the physical world evolves, enabling the creation of embodied agents capable of interacting with the world. 
However, embodied AI introduces risks, as interacting with real surroundings can cause significant harm~\citep{Amodei2016ConcretePI}. For this reason, substantial effort has identified a diverse range of necessary capabilities and designed benchmarks to evaluate them~\citep{yuan2026likephys, yuan2024videoglue, simeoni2025dinov3, assran2025vjepa2}. 
Even \textit{physical understanding} skills on their own are complex, spanning from comprehending the laws of physics~\citep{riochet2022intphys, bordes2025intphys2} to recognizing that causes precede their effects~\citep{xie2026yocausal}.
Conveniently, many of these can be assessed via a unified test~\citep{Reichenbach1956-REITDO-2}: knowing the Arrow of Time (AoT), i.e., distinguishing forward from reversed videos (Figure~\ref{fig:sec1_aot}).
Fortunately, previous work reported promising AoT performance for models like JEPA~\citep{han2026tracing, alrasheed2026latentvideo, vesessook2026temporal}. 
Still, this test is only meaningful if the direction is inferred from the semantic content of the video, 
and its validity would be undermined if predictions instead relied on nuisance variables.

\begin{figure}[t]
\centering
\includegraphics[width=0.45\textwidth]{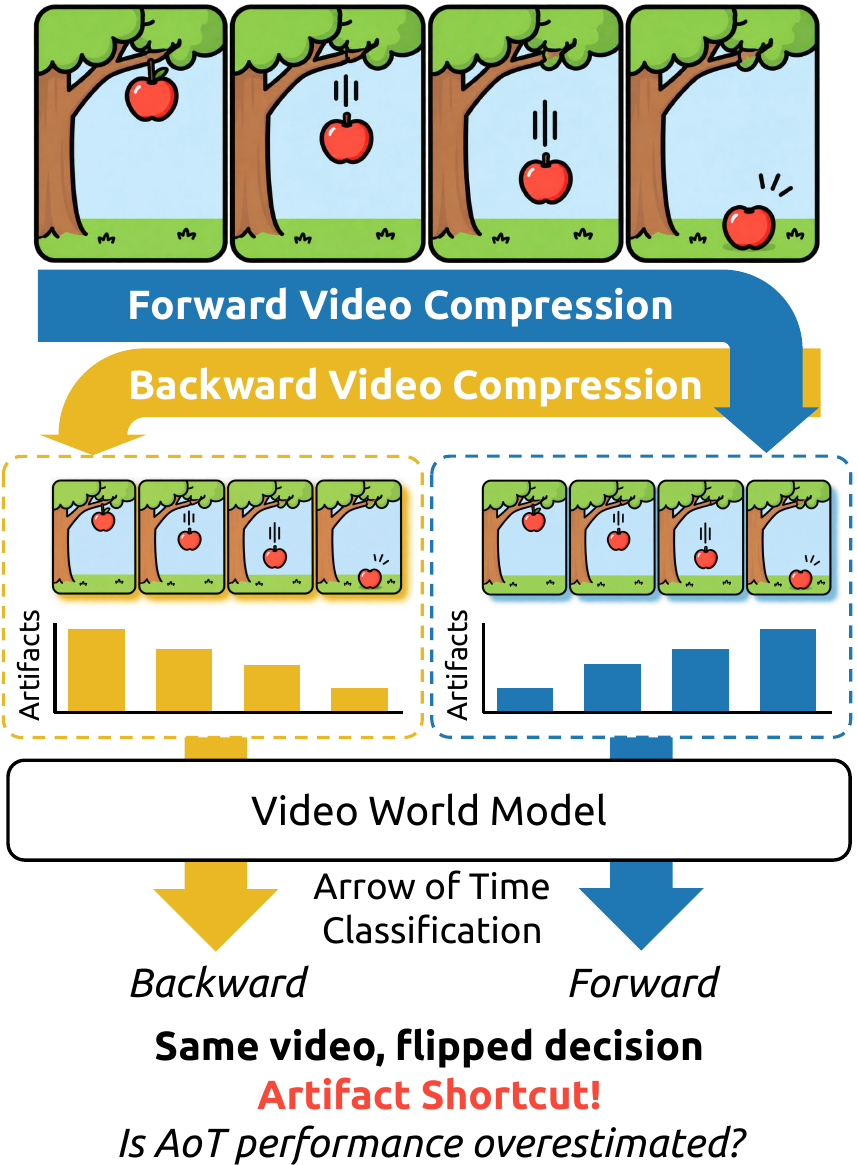}
\vspace{-4px}
\caption{
World models' temporal understanding may be overestimated. Video compression artifacts allow models to infer temporal direction without actually understanding the video content.
}
\label{fig:sec1_teaser}
\vspace{-10px}
\end{figure}

One such variable comes from video compression. Nearly all videos are stored compressed, and video codecs treat time asymmetrically: some frames are encoded as complete images, while others are encoded only as differences from other frames, varying image quality systematically along the video. In 2018, it was investigated if such codec information could be exploited to solve the AoT~\citep{Wei_2018_CVPR}, although the authors concluded that their model did not rely on such information. To the best of our knowledge, the impact of this shortcut across models and evaluation protocols has not been systematically examined (see Figure~\ref{fig:sec1_teaser}). 
If such spurious cues influence predictions across many models, this would have broader implications for the field, particularly for how we benchmark AoT capabilities and assess the current state of temporal understanding in world models. We therefore ask:
\vspace{-3px}
\begin{center}
    \textit{Do video and world models rely on compression artifacts, not only on video semantics, to tell the direction of time?}
\end{center}
\vspace{-3px}
To answer this question, we first examine directional compression artifacts propagating into the embedding space.
Video codecs impact the quality differently across the frames leaving measurable traces throughout the video.
We identify three such traces: blockiness, blur, and loss of fine detail. We find that these traces can be identified in both image and video embeddings, meaning that models carry information about how a video was compressed, not only what it shows.

To address if video and world models rely on these cues to solve the AoT, we propose two complementary tools. First, we test if models are sensitive to the video codec information with COCOCHAOS, a dataset of videos with no human-noticeable temporal content direction. Then, we evaluate their AoT performance in the absence of inter-frame codec information with AoT Codec-Free (AoT-CF). 

We test video codec sensitivity in two common paradigms: embedding probes~\citep{han2026tracing} and Violation of Expectation (VoE)~\citep{Garrido2025IntuitivePU}. Probes trained on compressed datasets can rely strongly on directional video codec cues, and VoE predictions also change with compression direction despite identical video semantics. These findings show that video codec cues influence AoT decisions under the evaluated protocols. This dependence can coexist with semantic temporal information in representations, making these cues crucial to account for when interpreting AoT accuracy as evidence of temporal understanding.

\noindent The primary contributions of this work are as follows:
\begin{itemize}
    \item We show that video codecs leave temporally asymmetric cues in images that remain decodable from the embeddings of a broad range of image and video models, providing a potential shortcut for AoT prediction.
    \item We introduce complementary benchmarks for separating video codec effects from semantics: COCOCHAOS measures sensitivity to the codec, while AoT Codec-Free evaluates performance when video codec cues are unavailable.
    \item We find that current AoT evaluations may overestimate temporal understanding in video and world models: under both probing and VoE, predictions are strongly influenced by encoding direction, not only by video semantics.
    
\end{itemize}

\section{Related Works}
\label{sec:rel_works}

\textbf{World Modeling} spans diverse approaches, most commonly self-supervised video models~\citep{zhao2024videoprism, wang2023videomaev2}, along with those operating in the latent space~\citep{assran2025vjepa2, murlabadia2026vjepa2_1}, and Multimodal Large Language Models~\citep{bai2025qwen3vl, yan2026internvideo3}. Image-trained representations can also support video tasks through fine-tuning~\citep{orlova2026frozen} or non-learning-based strategies~\citep{interno2026geophys}, making them relevant to our study as well, including self-supervised~\citep{he2022mae, caron2021dino, assran2023ijepa, oquab2023dinov2, simeoni2025dinov3, chen2020simclrv2}, vision-language~\citep{radford2021learning, zhai2023sigmoid}, and supervised methods~\citep{liu2022convnext, he2016resnet, simonyan2015vgg}. These models are often evaluated on tasks like action recognition~\citep{yuan2024videoglue}, retrieval~\citep{omama2025exploiting, Xiao2024FLAIRVW}, and segmentation~\citep{cuttano2026insid3, Kim2024COSMOSCS}. Some studies probe higher-level reasoning~\citep{musa2026whatwherehow}, including the ability to detect physical plausibility \citep{interno2026geophys}, understand causality~\citep{xie2026yocausal}, be interpretable~\citep{pach2025sparse, pach2026latent}, do in-context learning~\citep{Huang2026DissectingMI}, and predict components like speed~\citep{benaim2020speednet, wu2026seeingfastslow}. Intuitive physics has been particularly studied~\citep{musa2026whatwherehow, punzo2026videophysics, joseph2026interpreting}, with multiple benchmarks measuring physics understanding~\citep{yuan2026likephys, riochet2022intphys, bordes2025intphys2}.

\noindent \textbf{Understanding the Arrow of Time} has been widely studied in video models~\citep{pickup2014seeing, Wei_2018_CVPR, meding2019perceiving, vesessook2026temporal, Ghodrati2018VideoTP}, resulting in many benchmarks to assess understanding of temporal direction~\citep{Wei_2018_CVPR, xue2025seeing, bagad2025chirality, bagad2023testoftime}. Effort has gone into ensuring that test videos exhibit clear temporal direction~\citep{matta-etal-2026-way}. Research has also explored how to improve AoT understanding~\citep{Han2026TracingTA} and how temporal understanding can benefit other tasks including in generation~\citep{hong2021arrowgan}, pre-training~\citep{venkatraman2026temporal}, and reinforcement learning~\citep{grinsztajn2021there}. The task is firmly grounded in physics~\citep{Reichenbach1956-REITDO-2} and psychology and has also been studied in humans~\citep{kawabe2026presenting, nuthmann2005times, hanyu2023ready}. Temporal ordering is another form of temporal understanding~\citep{Misra2016ShuffleAL, Iyyer2016TheAM, Agrawal2016SortSS}, either by predicting full ordering~\citep{Lee2017UnsupervisedRL, Xu2019SelfSupervisedSL, Jenni2020VideoRL} or the odd one out~\citep{Ghodrati2018VideoTP}. This work takes a step toward systematically understanding what video models rely on when predicting the AoT.

\begin{figure*}[t]
    \centering
    \includegraphics[width=1\linewidth]{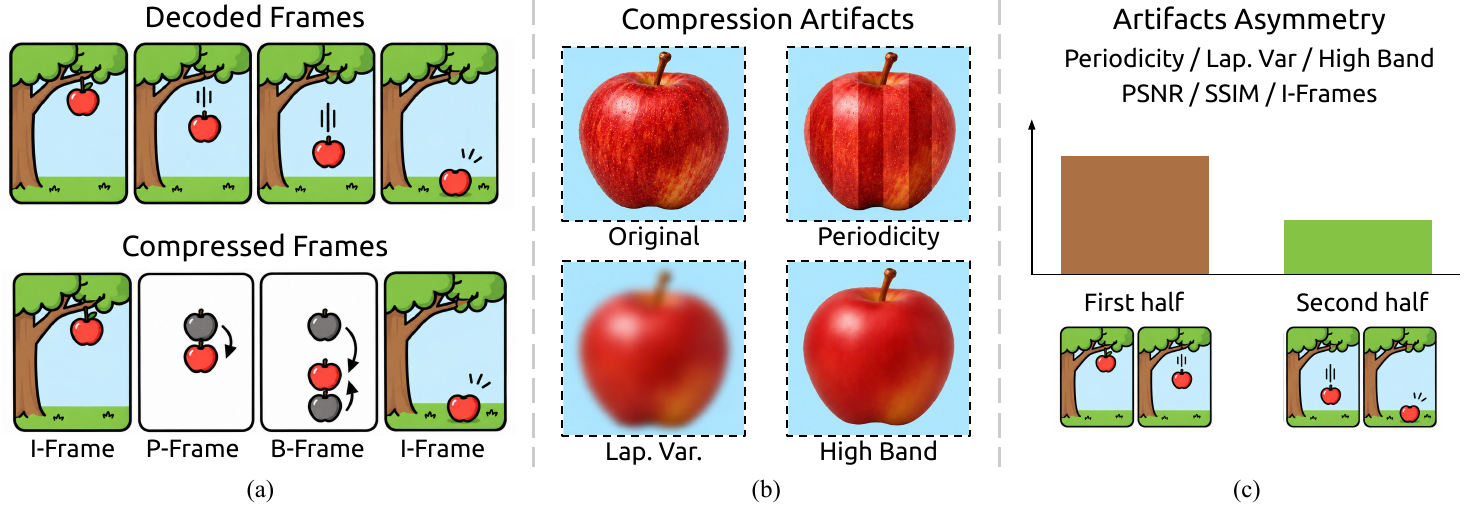}
    \vspace{-16px}
    \caption{(a) Video compression reduces redundancy at the cost of visual quality. 
    I-frames store full images, while P- and B-frames store only changes. P-frames reference past frames; B-frames reference both past and future frames. Hence, frame types vary in image quality, with I-frames typically being highest quality.
    (b) We identify three metrics capturing codec-induced quality degradation in images: periodicity measures compression-block seams, Laplacian variance (Lap. Var.) captures blurring, and high band measures the loss of high-frequency details and texture.
    (c) The codec causes image quality in videos to be temporally unbalanced. We divide each video into halves and sum the frame-level scores within each half; Figure~\ref{fig:codec_asymmetry} reports the percentage of videos where the first half scores higher for each quality metric.}
    \label{fig:3_examples}
    \vspace{-10px}
\end{figure*}
\noindent\textbf{Unexpected properties} in visual representations have been documented~\citep{Geirhos2020ShortcutLI}, including ability to predict camera metadata~\citep{ramos2025processing, Stojni2026InvisibleSW} or understand words despite image-only training~\citep{gjolbye2026vision}. These effects can enable new tools, like segmentation~\citep{kim2025seg4diff}, tracking~\citep{tumanyan2024dinotracker}, and control~\citep{bader2025stitch}. They can also be undesirable, like spurious correlations in vision models~\citep{darbinyan2023identifying, bader2025sub, Grommelt2024FakeOJ}. Spurious correlations also affect temporal tasks~\citep{dave2024nomore}, although prior work focused on artifact consistency in temporal ordering. Knowing that video codecs introduce temporal perturbations~\citep{Wang2006ExposingDF, Stamm2012TemporalFA, Bestagini2016CodecAG}, the influence of codec artifacts on AoT has been investigated, although prior work concluded that its model did not exploit codec information to solve the task~\citep{Wei_2018_CVPR}. Some even favor training on compressed videos~\citep{Wu2017CompressedVA}. We are the first to show that the temporally asymmetric quality introduced by standard video codecs is decodable from a broad range of image and video foundation-model embeddings, and these cues can impact AoT predictions under common evaluation protocols.

\section{Preliminaries}
Before presenting our main findings, we provide background on what we refer to as \textit{world models}, including their evaluation, and the basics of video codecs.

\noindent\textbf{World Models} learn semantic, spatial, and temporal representations of visual data to support understanding, prediction, and downstream reasoning. Their performance often builds on strong representations pretrained not only on video but also on static images~\citep{orlova2026frozen, interno2026geophys, zhou2024dino}, meaning a diverse range of vision encoders can serve as perceptual backbone for these models. These representations are a natural place for probing world models' internal capabilities~\citep{han2026tracing, joseph2026interpreting}.

Models with predictive objectives, like missing-patch or next-frame prediction (e.g., JEPA~\cite{assran2025vjepa2,murlabadia2026vjepa2_1}) offer a complementary evaluation approach based on Violation of Expectation (VoE)~\citep{Garrido2025IntuitivePU}. Prediction error provides a direct measure of how surprising an observed video is under the model’s learned expectations. Higher errors indicate greater violations of those expectations and, consequently, lower expected plausibility.

\noindent\textbf{Codecs} are compression algorithms reducing transmission and storage costs of media. As this paper focuses on video, we use the term \emph{codec} to refer to video inter-frame codecs. To achieve efficient compression, these codecs do not store each frame as a complete image, but take advantage of information redundancy by encoding different types of frames, most commonly I-, P-, and B-frames (see Figure~\ref{fig:3_examples}a). Of these, only I-frames contain complete images, allowing them to serve as strong reference points for other frames. P- and B-frames encode only the differences between frames. P-frames reference only previous frames, while B-frames can reference both previous and future frames. 

As a result, image quality can vary between frame types, with I-frames typically offering the highest quality. Quality may gradually decrease as subsequent frames move farther from strong reference points, such as I-frames. However, depending on the codec design, intermediate frames may incorporate additional mechanisms to mitigate this degradation, such as retaining less-compressed data or introducing additional reference frames. Taken together, these factors result in image quality that varies throughout the video. 

We consider three codecs. H.264 is the most universally supported codec, with a large portion of videos currently available on the internet compressed in this form. H.265 is newer and more efficient, capable of delivering similar visual quality at significantly while taking less space. VP9 is a royalty-free alternative developed by Google, offering similar quality to H.265 and becoming increasingly popular on YouTube and other streaming platforms.

We refer to videos as \textit{lossless} or \textit{codec-free} to denote the absence of inter-frame video codecs and do not imply the absence of other compression forms, like intra-frame JPEG.

\section{Do Models Encode Codec Artifacts?}
\label{sec:structure}
If codec-induced image quality asymmetries are detectable in the embeddings, the predictor could exploit these cues to solve AoT without either the embeddings or the predictor learning genuine, semantic-based temporal reasoning. In this section, we trace asymmetric artifacts from the codec, through the image, and into the embedding space, establishing that these cues are accessible to prediction modules.

\begin{figure}[t]
\centering
\includegraphics[width=0.47\textwidth]{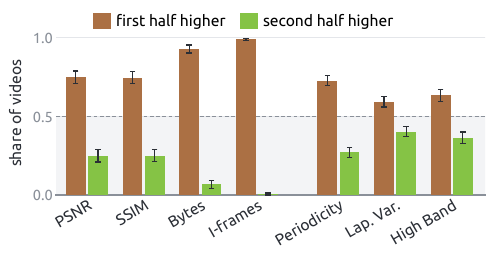}
\vspace{-10px}
\caption{Video codecs introduce compression artifacts that are temporally asymmetric across frames. On seven metrics, the sum of scores is higher in the first half than in the second, measured on the Xiph dataset and averaged over four codec configurations.}
\label{fig:codec_asymmetry}
\vspace{-10px}
\end{figure}

\subsection{Codecs Degrade Quality Unevenly Over Time}
Video codecs apply asymmetric compression, resulting in temporal variations in image quality (see Figure~\ref{fig:codec_asymmetry} and Supplementary Table~\ref{tab:codec_metrics}). We quantify this asymmetry with Xiph.org's collection of lossless videos encoded with four codec configurations (see Supplement for dataset and encoding details), which we evaluate using four measures spanning compression behavior and visual quality. For each measure, we sum values over sampled frames in the first and second halves of each video (see Figure~\ref{fig:3_examples}c) and report the percentage of videos for which the first half has the higher aggregate value. The effect is strongest in frame sizes (in bytes) and I-frame distributions: averaged across the four tested codecs, $93.1\%$ of videos contain more encoded bytes in the first half, and $99.2\%$ contain more I-frames in the first half. The same tendency appears in the similarity between raw and encoded frames, as measured by Peak Signal-to-Noise Ratio (PSNR) and Structural Similarity Index (SSIM)~\citep{wang2004image}: across the tested codecs, $75.0\%$ of videos have higher PSNR in the first half, and $74.8\%$ have higher SSIM.

\begin{cautionbox}
As quality skews toward the start of a video, compression statistics alone may reveal temporal direction, independent of scene content.
\end{cautionbox}

\begin{figure}[t]
\centering
\includegraphics[width=0.47\textwidth]{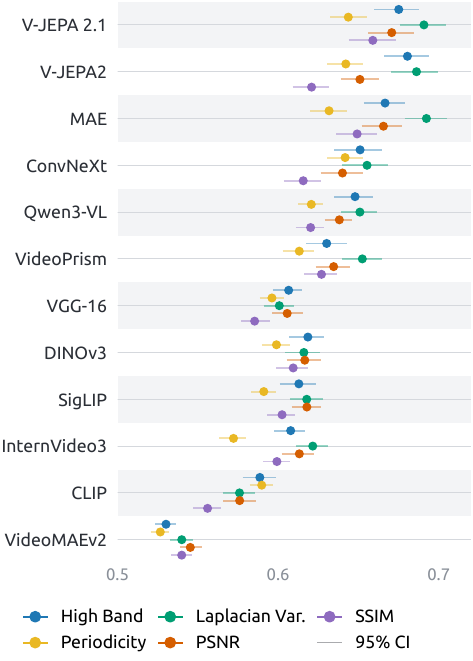}
\caption{Asymmetric codec information persists in model embeddings. For each frame, we create 8 versions encoded with varying numbers of preceding frames, and train a probe to predict the intensity of each artifact. Pairwise ranking accuracy across versions of the same frame shows that quality differences caused by a frame’s distance from video's start are detectable in the embedding spaces, with different models capturing this signal to varying degrees.}
\label{fig:sec3_models}
\vspace{-10px}
\end{figure}

\subsection{Asymmetry is Visible in the Frames Alone}
\label{sec:sigs_in_imgs}
Even without direct access to the video metainformation or original videos, asymmetric artifacts created by the codec can be found in the frames. We identify three measurable artifacts: \textit{Periodicity}, the strength of a repeating 4-pixel horizontal edge pattern aligned with codec block boundaries, as a proxy for blockiness, inspired by~\citep{Wang2000BlindMO}; \textit{Laplace Variance} (Lap. Var.), the variance of the image Laplacian, as a measure of sharpness~\citep{pech2000diatom}; and \textit{High Band}, the log fraction of spectral power in the highest $25\%$ of radial frequencies, as a measure of fine detail, inspired by~\citep{dzanic2020fourier} (see Figure~\ref{fig:3_examples}b for visualizations and the Supplement for metric details).

In Figure~\ref{fig:codec_asymmetry}, we report the percentage of Xiph videos for which each metric is higher in the first half than the second. %
Across all metrics, encoded frame quality is skewed toward the first half of the video. Periodicity shows a particularly strong imbalance: averaged across codecs, $72.6\%$ of videos have higher periodicity in the first half than in the second. This effect is strongest for H.265, where the proportion reaches $83\%$ (see Supp. Table~\ref{tab:img_metrics}). Laplacian variance and high band also show this asymmetry, with higher values in the first half for $59.5\%$ and $63.5\%$ of videos, respectively.

The same imbalance can be observed in real, commonly used datasets: Something-Something v2 (SSv2)~\citep{goyal2017something}, Kinetics-400 (K400)~\citep{carreira2017quo}, and Egocentric-10K (Ego10K)~\citep{buildaiegocentric10k2025} (Factory 51 subset~\citep{voxel51egocentric10ksubset2025}), as demonstrated in Supplementary Table~\ref{tab:img_metrics}. Since the encodings of these datasets are less controlled, we report only the last applied encoding, which may not be the only one. Indeed, the number of encoding stages may vary across videos within the same dataset, depending on curation. We find that all three datasets show some skew towards the beginning of the videos, especially in periodicity, with SSv2 being higher in as much as $71.3\%$ of the videos. 

\begin{cautionbox}
Directional cues survive decoding: differences are visible in the pixels themselves, so a model need not see any codec metadata to exploit them.
\end{cautionbox}

\subsection{Artifacts Can be Seen in Deep Embeddings}
All measured embedding spaces retain information about compression-induced quality differences independent of visual content (Figure~\ref{fig:sec3_models}). To isolate compression effects from visual content, we compare multiple compressed versions of the exact same frame. We sample eight frames from the second half of each Xiph clip. For each frame, we create eight versions by starting the encoding at different earlier points in the clip. This places the same frame at different positions in the encoded sequence, ranging from an I-frame to seven grid steps after the encoding start. The visual content is therefore identical across the eight versions, while their compression histories and resulting distortions differ. 

For each version, we extract spatially averaged features from the encoder’s last layer and compute five quality measures: PSNR, SSIM, Laplacian variance, high band, and periodicity. We then center both the features and quality measures within each frame by subtracting their mean across the eight versions. This removes information shared across versions, including the frame’s visual content, and leaves variation associated with compression. For each encoder and codec, we train ridge probes to predict the quality measures from these centered features. We evaluate the probes using pairwise ranking. For each frame, the eight versions form 28 pairs, and we measure how often the probe correctly predicts which version has higher quality. We report ranking accuracy averaged across codecs. Chance performance is $0.5$, and error bars show $95\%$ bootstrap confidence intervals from $1,000$ clip-level resamples.

Across all five quality metrics, we find that differences induced by a frame’s temporal position during encoding are large enough to be captured in the embedding spaces of many models. Especially for V-JEPA 2.1, V-JEPA 2, and MAE, where Laplacian variance can be ordered with $69.1\%$, $68.6\%$, and $69.2\%$ accuracy, respectively.

\begin{riskbox}
  Compression signals are visible to prediction modules; apparent AoT
  understanding may reflect \emph{artifact exploitation}, not visual reasoning.
\end{riskbox}

\begin{figure}[t]
\centering
\includegraphics[width=\columnwidth]{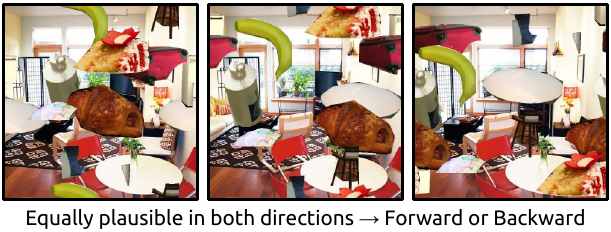}
\caption{Because semantic content is equally plausible in both directions in our COCOCHAOS benchmark, codec sensitivity is isolated. With COCO objects moving randomly across a static background, we test how sensitive models are to codec information.}
\label{fig:sec4_cocochaos}

\vspace{1em}

\includegraphics[width=\columnwidth]{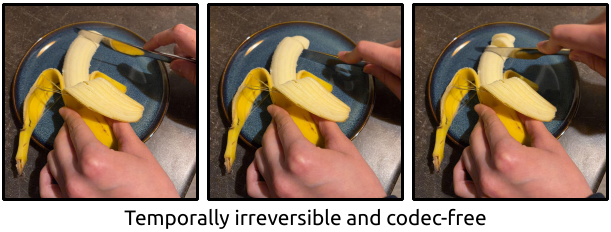}
\caption{Our AoT Codec-Free benchmark exhibits inherently irreversible dynamics, but videos are not compressed with a codec. This allows us to evaluate AoT understanding without codec cues.}
\label{fig:sec4_aotcf}
\end{figure}

\begin{figure*}[!t]
\centering
\includegraphics[width=1\textwidth]{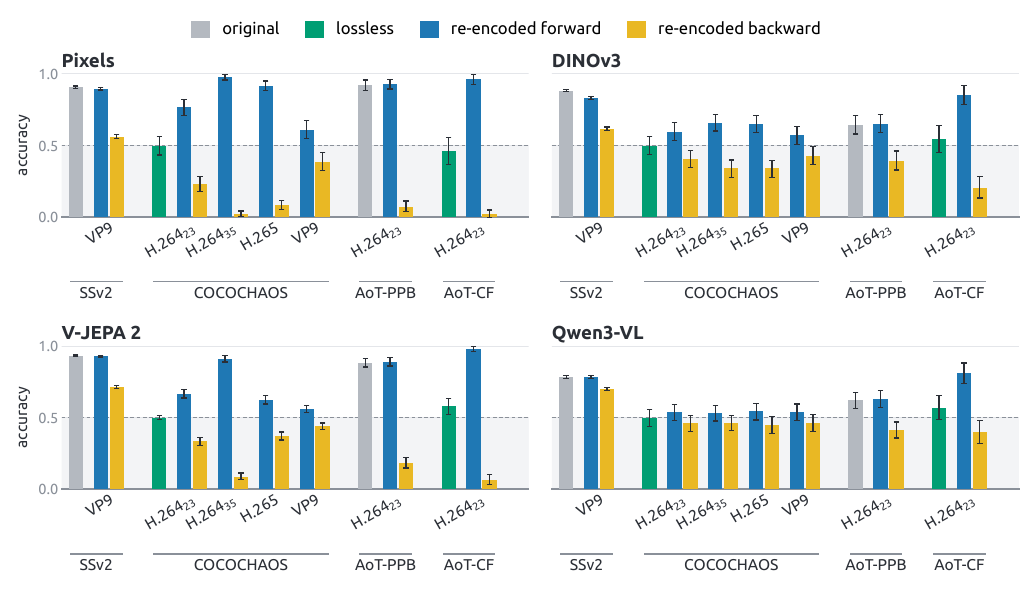}
\caption{Probing-based evaluations trained on compressed videos are sensitive to codec direction. A linear probe is trained on SSv2~\citep{goyal2017something} to classify videos as forward/backward, then held fixed and tested on various datasets. Probes are more accurate when the last encoding is forward, %
showing that the SSv2-trained probe is sensitive to these encodings. %
Lossless AoT-CF accuracy is lower than with forward encoding, hinting this evaluation type can overestimate semantic AoT understanding by attributing codec-influenced performance to semantics.}
\label{fig:sec5_probes}
\end{figure*}

\section{Can we Split Codec Cues from Semantics?}
To assess if world models exploit codec cues when solving AoT task, we need to isolate codecs from video semantics. We propose two benchmarks. First, COCOCHAOS measures sensitivity to encoding artifacts using videos with no human-noticeable temporal cues. Second, AoT-CF tests AoT performance in the absence of inter-frame codec cues using videos without temporally imbalanced compression artifacts.

\subsection{Removing Time, but Keeping the Codec: \\COCOCHAOS}
To test sensitivity to video codec-induced temporal cues, we introduce \textit{COCOCHAOS}, a benchmark of videos without clear temporal direction for humans. The dataset consists of 100 videos, each with 72 frames generated from COCO~\citep{lin2014coco} images. Each video features 10 randomly selected cut-out objects moving along straight-line trajectories over a randomly selected full-image background. The large number of moving parts is sufficient to induce codec artifacts, while their random motion is designed to avoid consistent temporal cues detectable by humans, allowing us to isolate the effect of the inter-frame codec. 
We encode the dataset using H.264/23, H.264/35, H.265, and VP9, %
in both directions, to examine how temporal prediction differs between these encoding directions and lossless version. 

We conduct a user study to verify whether participants can identify generation direction of COCOCHAOS videos. Specifically, we use a two-alternative forced-choice (2AFC) task in which participants are shown the forward and time-reversed versions of the same video and asked to identify the forward version. A total of ten participants took part in the study. Further details are provided in the Supplement.

Overall participant accuracy is $50.6\%$, with a $95\%$ CI of $47.5\%$--$53.7\%$, which includes chance performance ($50\%$). Inter-participant agreement is similarly low, with a mean pairwise agreement of only $49.2\%$.

\subsection{Removing the Codec, but Keeping the Time: \\AoT Codec-Free}
AoT Codec-Free (AoT-CF) is designed to assess world models’ performance on AoT in the absence of inter-frame codec cues. Inspired by AoT-PsyPhyBENCH (AoT-PPB)~\citep{matta-etal-2026-way}, AoT-CF comprises 100 videos depicting tasks with inherently unidirectional temporal dynamics, a property further validated through a human study. It covers a diverse range of activities, including gravity-driven motion, object deformation, and disturbances to initially stationary objects. To ensure the videos are video codec-free, we capture them using the iPhone's Burst mode, which records 10 frames per second as individual images, and retain the frames as individual images. 

Inspired by AoT-PPB~\citep{matta-etal-2026-way}, we conduct a user study to verify that AoT-CF videos exhibit a clear temporal direction, such that humans can reliably distinguish forward from backward playback. This study includes ten participants and follows the same 2AFC experimental setup as the COCOCHAOS study. All participants achieve $100\%$ accuracy, confirming that the forward and backward versions of AoT-CF videos are reliably distinguishable.
\section{Do Models Rely on Codec Cues to Solve AoT?}
Performance on tested AoT tasks is noticeably affected by the presence and direction of video compression cues. We show that both VoE and probes trained on compressed videos are sensitive to compression direction and AoT accuracy moves closer to chance when codec information is unavailable. Using these common evaluation protocols could therefore lead to overestimating temporal understanding.

\subsection{Probes can be Sensitive to Codecs}
\label{sec:probes}
Probing-based evaluations of embedding capabilities trained on codec-compressed videos can be sensitive to codec traces and their performance declines substantially when these cues are unavailable (see Figure~\ref{fig:sec5_probes}). We test this by training a probe on each embedding space; specifically, we train a logistic-regression classifier with SSv2~\citep{goyal2017something} to predict forward from backward, and then hold it frozen for evaluation on all datasets. We use four input spaces: image pixels, DINOv3~\citep{simeoni2025dinov3}, V-JEPA2~\citep{assran2025vjepa2}, and Qwen3-VL~\citep{bai2025qwen3vl}. Evaluation is shown on the SSv2 validation set, COCOCHAOS, AoT-PPB~\citep{matta-etal-2026-way}, and AoT-CF, reporting results for the original videos (either lossless or using their original codecs), as well as versions codec-encoded in the forward and backward directions; for SSv2 and AoT-PPB, we reencode the videos using the same codec as in the original dataset.

First, the results in Figure~\ref{fig:sec5_probes} reveal that the prediction is consistently sensitive to codec direction cues. Across all datasets, embedding spaces, and codecs, the probe predicts a higher proportion of videos accurately when they are forward-(re)encoded than when they are backward-(re)encoded. Since the video content is held fixed across encoding directions, the resulting gap reflects changes in the probe's predictions induced by codec cues alone. Our COCOCHAOS benchmark isolates this effect particularly well, revealing the strong influence of codec cues on the AoT predictions: for example, H.264$_{35}$ on pixels predicts $98\%$ of forward-encoded videos accurately, compared with only $2\%$ of backward-encoded videos. Importantly, this sensitivity persists even for videos depicting verified irreversible processes, as in AoT-PPB~\citep{matta-etal-2026-way}.

Second, our results show that evaluating with compressed-video-trained probes and compressed inputs can overestimate genuine ability to predict AoT. 
On our AoT-CF benchmark, performance on the lossless version is substantially lower than on the forward-encoded version in all four embedding spaces. 
Even if models have some AoT understanding, training and evaluating only on compressed videos could overestimate semantic understanding by attributing all performance to semantic content, when codec cues also contribute.
SSv2 and AoT-PPB also support this interpretation, as their original and forward-reencoded versions perform similarly, suggesting that codec cues are already present. Moreover, lossless AoT-CF performance remains low overall, with even the probes trained on video pre-trained V-JEPA 2 and Qwen3-VL embeddings achieving only $58\%$ and $57\%$, respectively.

\subsection{Violation of Expectation Responds to Codecs}

\begin{figure}[t]
\centering
\includegraphics[width=0.47\textwidth]{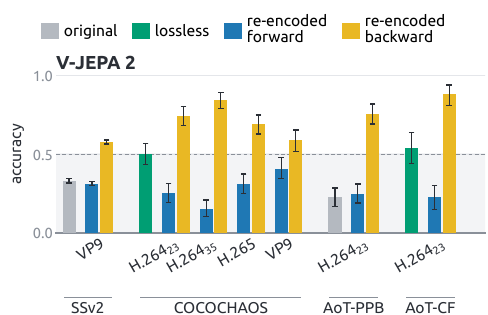}
\caption{Model embeddings remain sensitive to encoding direction when evaluating AoT understanding via VoE. This approach uses prediction error as a proxy for \textit{surprise}, assuming that realistic scenarios should be less surprising. Predictions frequently flip under reencoding-direction changes despite identical semantic content. Regardless of which direction is labeled \textit{more surprising}, accuracy moves closer to chance when codec cues are removed.}
\label{fig:sec5_voe}
\end{figure}

VoE-based evaluations~\citep{Garrido2025IntuitivePU} are also sensitive to codec artifacts (see Figure~\ref{fig:sec5_voe}). 
VoE provides a direct view of a model’s pre-trained capabilities without requiring an additional AoT classifier dependent on training data. Inspired by previously established protocol~\citep{bordes2025intphys2}, the model receives a context window containing between two and six tubelets. The prediction module then predicts the next two tubelets, with surprise quantified as the L1 distance between predicted and target features. We compare surprise of forward and backward versions of the same sequence. Each evaluation clip contains 16 frames (8 tubelets), and its score is averaged over context window lengths $c \in \{2,3,4,5,6\}$.

In Figure~\ref{fig:sec5_voe}, we measure VoE on V-JEPA 2 (ViT-L)~\citep{assran2025vjepa2}. We find again that predictions are sensitive to codec cues and can change due to the cues alone, without change in semantics. While no additional training is required, we must determine the sign of the prediction. To report results, we follow the convention that greater surprise indicates lower plausibility. Paradoxically, when codec cues are present, V-JEPA 2 finds reversed videos less surprising. One could therefore consider treating higher surprise as a predictor of forward-played videos. 
Nevertheless, the model’s ability to distinguish forward from backward playback, regardless of label sign, drops when codec cues are removed.

\section{Are Other Probes Sensitive to Codec Cues?}

Codec cues are broadly present, remaining visible in intermediate layers and influencing attention-based probes trained on compressed videos. Prior work probes models in various ways, including at intermediate layers and with other probing methods, such as attention-based probes. We examine the sensitivity of these strategies to codec effects to understand how our findings may impact other analysis forms.

\begin{figure*}[h]
\centering
\includegraphics[width=1\textwidth]{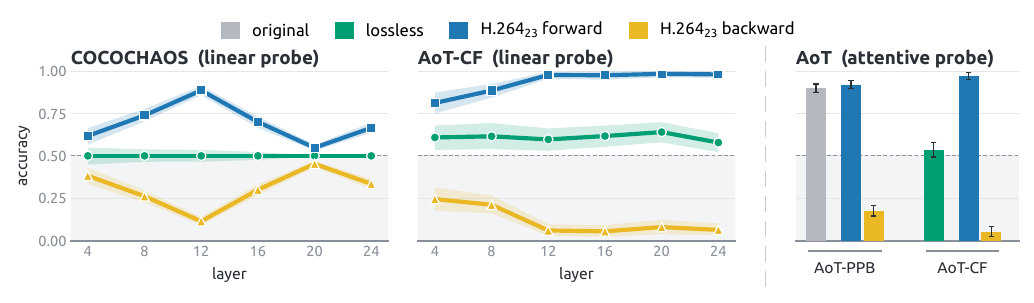}
\caption{(left, center) Codec information remains detectable in intermediate representations. We again train linear probes on SSv2 to classify video direction, this time using intermediate representations. In some cases, intermediate representations are even more sensitive than the final layer (see layer 12, COCOCHAOS). On AoT-CF, lossless performance improves little beyond layer 4. (right) Codec information influences attention-based probes trained on compressed videos, which exhibit similar patterns to linear probes.}
\label{fig:sec7_ablations}
\end{figure*}

\subsection{Attention Probes can be Sensitive to Codecs}
Attention-based probes trained on compressed videos are also sensitive to codec direction cues (see Figure~\ref{fig:sec7_ablations}). Previous work showed promising results on V-JEPA with an attention-based probe~\citep{han2026tracing}, so we test whether attention-based probing is similarly sensitive to codec information on V-JEPA 2. This probing strategy operates on cross-attention pooling, with a single learned query to attend over all tokens, followed by a small MLP for forward-backward classification trained with cross-entropy loss. It uses around 13.7M parameters, compared with only ~8K in our previous probe.

Like our earlier probe, the attention probe is sensitive to codec information on both AoT-PPB and AoT-CF. On AoT-PPB, the accuracy drops from $92\%$ with forward reencoding to just $18\%$ with backward reencoding. On lossless AoT-CF, it reaches only $54\%$, compared to $97\%$ when codec information is available. This suggests that evaluation on traditionally encoded datasets can also overestimate genuine AoT understanding on attention probes.

\subsection{Codec Information is Visible in Earlier Layers}
We find that codec information is also available in intermediate-layer representations (see Figure~\ref{fig:sec7_ablations}). Beyond probing the final layer, prior work has examined intermediate layers to identify where specific capabilities emerge~\citep{joseph2026interpreting}. We examine the sensitivity of linear probes trained with compressed videos on V-JEPA 2’s intermediate layers, using the same setup as in Section~\ref{sec:probes}, to determine whether codec artifacts also affect such evaluations.

On both COCOCHAOS and AoT-CF, probes trained with compressed data on intermediate layers are more likely to accurately predict forward-encoded videos than backward, while predictions on lossless videos remain relatively closer to chance. On COCOCHAOS, intermediate layers can be even more sensitive than the final layer, with layer 12 showing the strongest effect: it has $89\%$ accuracy on forward-encoded videos, compared with only $11\%$ on backward-encoded videos. On AoT-CF, lossless performance improves little beyond layer 4, which achieves $61\%$ accuracy compared with $58\%$ at the final layer.

\section{Conclusion}

In this work, we showed that codec direction cues can influence AoT evaluation in video and world models, and that performance is closer to chance when these nuisance cues are removed. %
To this end, we introduced two complementary benchmarks to isolate the impact of codec artifacts and semantic direction on predictions.
We also demonstrated that asymmetric frame-quality degradation introduced by codecs leaves detectable signatures in both the images themselves and the embedding spaces of a wide range of vision models. 

This work highlights how easily misleading conclusions about models’ temporal understanding can arise without careful consideration to evaluation protocol, thereby contributing to more reliable assessments of AoT capabilities. A genuine understanding of AoT is a necessary condition for assessing whether a system broadly understands the physical world. Incorrectly concluding that models have learned general and complex rules governing the world around us may have important safety implications. Beyond evaluation, our findings may also inform research on models trained with temporal objectives, offering insights into how such objectives can be leveraged to learn stronger representations.

\section*{Acknowledgements}
Work of Dawid Rymarczyk and Bartosz Zieliński was funded by “Interpretable and Interactive Multimodal Retrieval in Drug Discovery” project. The “Interpretable and Interactive Multimodal Retrieval in Drug Discovery” project (FENG.02.02-IP.05-0040/23) is carried out within the First Team programme of the Foundation for Polish Science co-financed by the European Union under the European Funds for Smart Economy 2021-2027 (FENG). Work of Jessica Bader and Mateusz Pach was funded in whole or in part by National Science Centre (Poland) grant number 2023/50/E/ST6/00469. Views and opinions expressed are, however, those of the authors only and do not necessarily reflect those of the European Union or European Commission. Neither the European Union nor the European Commission can be held responsible for them. This work was supported in part by the Pioneer Centre
for AI, DNRF grant number P1. Mateusz Pach would like to
thank the European Laboratory for Learning and Intelligent
Systems (ELLIS) PhD program for support. Some experiments were performed on servers purchased with funds from the flagship project entitled “Artificial Intelligence Computing Center Core Facility” from the DigiWorld Priority Research Area within the Excellence Initiative – Research University program at Jagiellonian University in Kraków.

{
    \small
    \bibliographystyle{ieeenat_fullname}
    \bibliography{main}
}

\clearpage
\setcounter{page}{1}
\maketitlesupplementary

\section{The Xiph Dataset}
The dataset is made up of raw video frames, which we use as a clean data source. This includes 50 clips each from two short films: Elephant's Dream (ED)~\citep{kurdali2006elephants} and Big Buck Bunny (BBB)~\citep{blender2008bigbuckbunny}. These films are divided into clips by first removing the titles and captions then splitting the remaining portions by a large mean frame difference relative to the neighboring frame, signaling a change in content. Long scenes are split into smaller portions, of at most 10 seconds. The longest 50 clips are then selected from each movie. This results in 100 clips ranging from 2.7 to 10 seconds, with a median of about 5.1 (BBB) and 5.6 (ED) seconds.

We retain the raw images, as well as encoding the videos in four ways: H.264/23, H.264/35, H.265, and VP9. For H.264, we consider two compression settings, using Constant Rate Factor (CRF). CRF controls the level of compression, with higher values corresponding to more aggressive compression; 23 is the default and 35 a high-compression setting~\citep{rizal2019objective}. This allows us to assess the impact of compression level within the same codec. If training is necessary, we train on the clips from one film and evaluate on the other. Otherwise we evaluate on the clips from both films.

\section{Codec encoding details}
All compressions are applied with \texttt{ffmpeg} using the following flags:\\
\textbf{H.264:}\\ \texttt{-c:v libx264 -pix\_fmt yuv420p} \\
\textbf{H.264/35:} \\\texttt{-c:v libx264 -pix\_fmt yuv420p -crf 35}\\
\textbf{H.265:} \\\texttt{-c:v libx265 -pix\_fmt yuv420p}\\
\textbf{VP9:}\\ \texttt{-c:v libvpx-vp9 -pix\_fmt yuv420p}\\

\section{Codecs Degrade Quality Unevenly Over Time Extended}
We include here the full results described in Section~\ref{sec:structure}, in Table~\ref{tab:codec_metrics}.

\begin{table}[t]
\centering
\small
\setlength{\tabcolsep}{4pt}
\caption{
Typically, the first half of encoded videos is of higher quality than the second.
Using the Xiph dataset, we compare each cumulative quality metric across both halves and report the proportion of videos for which the first half scores higher.}
\begin{tabular}{lcccc}
\toprule
Codec & PSNR & SSIM & Bytes & I-Frames \\
\midrule
\color{gray}Chance & \color{gray}50.0 & \color{gray}50.0 & \color{gray}50.0 & \color{gray}50.0\\
H.264/23 & 74.0 {\scriptsize\color{gray}$\pm$2.5} & 74.5 {\scriptsize\color{gray}$\pm$2.5} & 92.0 {\scriptsize\color{gray}$\pm$1.9} & 99.8 {\scriptsize\color{gray}$\pm$0.3} \\
H.264/35 & 66.0 {\scriptsize\color{gray}$\pm$2.4} & 66.5 {\scriptsize\color{gray}$\pm$2.4} & 95.5 {\scriptsize\color{gray}$\pm$1.5} & 99.8 {\scriptsize\color{gray}$\pm$0.3} \\
H.265 & 74.0 {\scriptsize\color{gray}$\pm$2.5} & 77.5 {\scriptsize\color{gray}$\pm$2.4} & 90.5 {\scriptsize\color{gray}$\pm$2.2} & 100.0 {\scriptsize\color{gray}$\pm$0.0} \\
VP9 & 86.0 {\scriptsize\color{gray}$\pm$2.4} & 80.5 {\scriptsize\color{gray}$\pm$2.7} & 94.5 {\scriptsize\color{gray}$\pm$1.7} & 97.0 {\scriptsize\color{gray}$\pm$1.2} \\
Avg. & 75.0 & 74.8 & 93.1 & 99.2 \\
\bottomrule
\end{tabular}
\label{tab:codec_metrics}
\end{table}

\section{Asymmetry is Visible in the Frames Alone Extended}
We include here the full results described in Section~\ref{sec:sigs_in_imgs} in Table~\ref{tab:img_metrics}. We select three frame-quality metrics that exhibit asymmetry: periodicity, Laplacian variance, and high band. 

Periodicity is a measure used to quantify blockiness. Similar measures have been used before~\citep{Wang2000BlindMO}. It is calculated from luma plane of one frame, where $H$ is height and $W$ is width of the frame
$Y \in \mathbb{R}^{H \times W}$
as follows:

\noindent1) Absolute horizontal second difference, averaged over rows
 $$d(x) = \frac{1}{H} \sum_{y=1}^{H} \bigl| Y_{y,x} - 2\,Y_{y,x+1} + Y_{y,x+2} \bigr|, 
x = 1, \dots, W-2$$
2) Truncate to a multiple of the grid period (P = 4)
$$N = P \left\lfloor \frac{W-2}{P} \right\rfloor$$
3) Phase profile: mean of d over columns sharing the same phase mod P
$$p(\phi) = \frac{P}{N} \sum_{k=0}^{N/P - 1} d(kP + \phi + 1),
 \phi \in \{0, 1, \dots, P-1\}$$
4) Periodicity: peak phase over mean phase
$$\mathrm{Periodicity}(Y) = \frac{\max_{\phi} p(\phi)}{\frac{1}{P} \sum_{\phi=0}^{P-1} p(\phi) + \varepsilon},P = 4,\ \varepsilon = 10^{-8}$$
$P=4$ is chosen because codec compression blocks come in multiplicities of 4.

Laplacian variance quantifies image blur, with lower values indicating greater blurring. We compute it following prior work~\citep{pech2000diatom}; see the cited work for the mathematical formulation.

High Band measures fine-grained image detail. Inspired by prior Fourier-based analyses~\citep{dzanic2020fourier}, given a luma plane of one frame, mean-subtracted 
$$Y \in \mathbb{R}^{H \times W}, \qquad
\bar{Y} = \frac{1}{HW} \sum_{y,x} Y_{y,x}$$
we compute it as follows:

\noindent1) 2D discrete fourier transform of the mean-subtracted frame
$$F(u,v) = \sum_{y=0}^{H-1} \sum_{x=0}^{W-1} \bigl( Y_{y,x} - \bar{Y} \bigr)\,
         e^{-2\pi i \left( \frac{u y}{H} + \frac{v x}{W} \right)}$$
2) Power spectrum
$$S(u,v) = \bigl| F(u,v) \bigr|^2$$
3) Normalised frequencies (cycles/pixel, in $[-1/2, 1/2)$) and radial frequency
$$f_y(u) = \frac{u}{H} \ \text{(wrapped to } [-\tfrac12, \tfrac12)\text{)},$$
$$f_x(v) = \frac{v}{W} \ \text{(wrapped to } [-\tfrac12, \tfrac12)\text{)}$$

$$r(u,v) = \frac{\sqrt{f_y(u)^2 + f_x(v)^2}}{\sqrt{1/2}} \in [0, 1]$$
4) High-band set
$$\mathcal{B} = \{ (u,v) : r(u,v) \ge \tau \}, \qquad \tau = 0.75$$
5) High-band power share (logged)
$$\mathrm{HighBand}(Y) = \ln\!\left(
  \frac{\sum_{(u,v) \in \mathcal{B}} S(u,v)}
       {\sum_{u,v} S(u,v) + \varepsilon_1}
  + \varepsilon_2 \right)$$
 $$\varepsilon_1 = 10^{-8},\ \varepsilon_2 = 10^{-12}$$

\begin{table}[t]
\centering
\small
\setlength{\tabcolsep}{4pt}
\caption{Codec-related information can be read from the images, e.g., in terms of blockiness, sharpness, and fine details.  *~marks the last applied codec, not necessarily the only one.}
\begin{tabular}{llccc}
\toprule
\multirow{2}{*}{Dataset} & \multirow{2}{*}{Codec} & Periodicity & Lap. Var. & High Band \\
& & \textit{blockiness} & \textit{sharpness} & \textit{fine detail} \\
\midrule

\multicolumn{2}{c}{\color{gray}Chance} & \color{gray}50.0 & \color{gray}50.0 & \color{gray}50.0 \\
\midrule
\multirow{5}{*}{Xiph} & Raw & 47.0 {\scriptsize\color{gray}$\pm$5.0} & 47.0 {\scriptsize\color{gray}$\pm$4.8} & 55.0 {\scriptsize\color{gray}$\pm$4.8} \\
& H.264/23 & 69.5 {\scriptsize\color{gray}$\pm$2.5} & 58.5 {\scriptsize\color{gray}$\pm$1.9} & 65.5 {\scriptsize\color{gray}$\pm$2.5} \\
& H.264/35 & 76.5 {\scriptsize\color{gray}$\pm$2.8} & 60.5 {\scriptsize\color{gray}$\pm$2.4} & 65.5 {\scriptsize\color{gray}$\pm$2.9} \\
& H.265 & 83.0 {\scriptsize\color{gray}$\pm$2.5} & 59.0 {\scriptsize\color{gray}$\pm$2.1} & 57.5 {\scriptsize\color{gray}$\pm$2.4} \\
& VP9 & 61.5 {\scriptsize\color{gray}$\pm$3.1} & 60.0 {\scriptsize\color{gray}$\pm$2.0} & 65.5 {\scriptsize\color{gray}$\pm$2.3} \\
\multicolumn{2}{c}{Avg. (w/o Raw)} &  72.6 & 59.5 & 63.5 \\
\midrule
SSv2 & VP9* & 71.3 {\scriptsize\color{gray}$\pm$0.3} & 57.2 {\scriptsize\color{gray}$\pm$0.3} & 64.1 {\scriptsize\color{gray}$\pm$0.3} \\
K400 & H.264* & 67.8 {\scriptsize\color{gray}$\pm$0.3} & 55.1 {\scriptsize\color{gray}$\pm$0.4} & 60.8 {\scriptsize\color{gray}$\pm$0.4} \\
Ego10K & H.265* & 74.8 {\scriptsize\color{gray}$\pm$2.1} & 50.7 {\scriptsize\color{gray}$\pm$2.4} & 52.9 {\scriptsize\color{gray}$\pm$2.5} \\
\multicolumn{2}{c}{Avg.} & 71.3 & 54.3 & 59.3 \\
\bottomrule
\end{tabular}
\label{tab:img_metrics}
\end{table}

\section{Artifacts Can be Seen in Deep Embeddings Extended}
All models are trained on individual images; video inputs consist of repeated instances of the same image. Features are standardized and targets z-scored, separately for each codec. $\lambda$ is selected independently for each target via 5-fold cross-validation over values in $[10^{-5}, 10^2]$, sampled at half-decade intervals and scaled by $n$, the number of training samples. Cross-validation folds are grouped by video/clip, ensuring that frames from the same video never appear in both training and validation folds. Results are averaged across six seeds, each trained on a random 80\% split: three trained on BBB and evaluated on ED, and three trained on ED and evaluated on BBB. The $95\%$ CIs are obtained with a percentile cluster boostrap over the test units (1000 resamples): we resample the Xiph test clips with replacement, keeping all frames of the unit together, and recompute the metric averaged over the three probe seeds on each resample. Probes are not refit, so the intervals reflect test-set sampling variability only. Spearman CIs use full-sample ranks (approximation error $< 0.002$).

\section{User Study Setup}
\begin{figure}[H]
\centering
\includegraphics[width=0.47\textwidth]{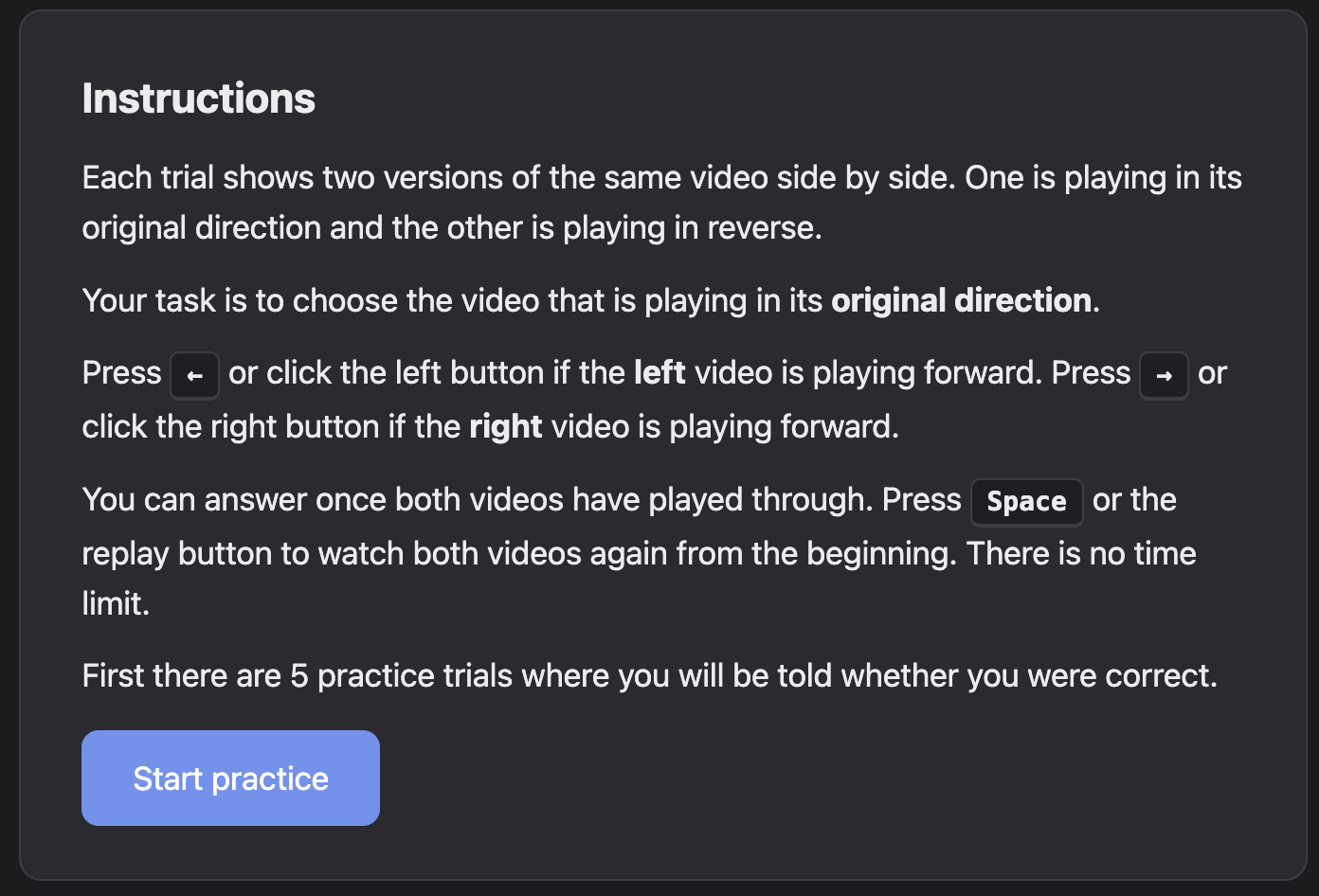}
\caption{The instructions given to participants of the user studies.}
\label{fig:userstudy_instructions}
\end{figure}

\begin{figure}[H]
\centering
\includegraphics[width=0.47\textwidth]{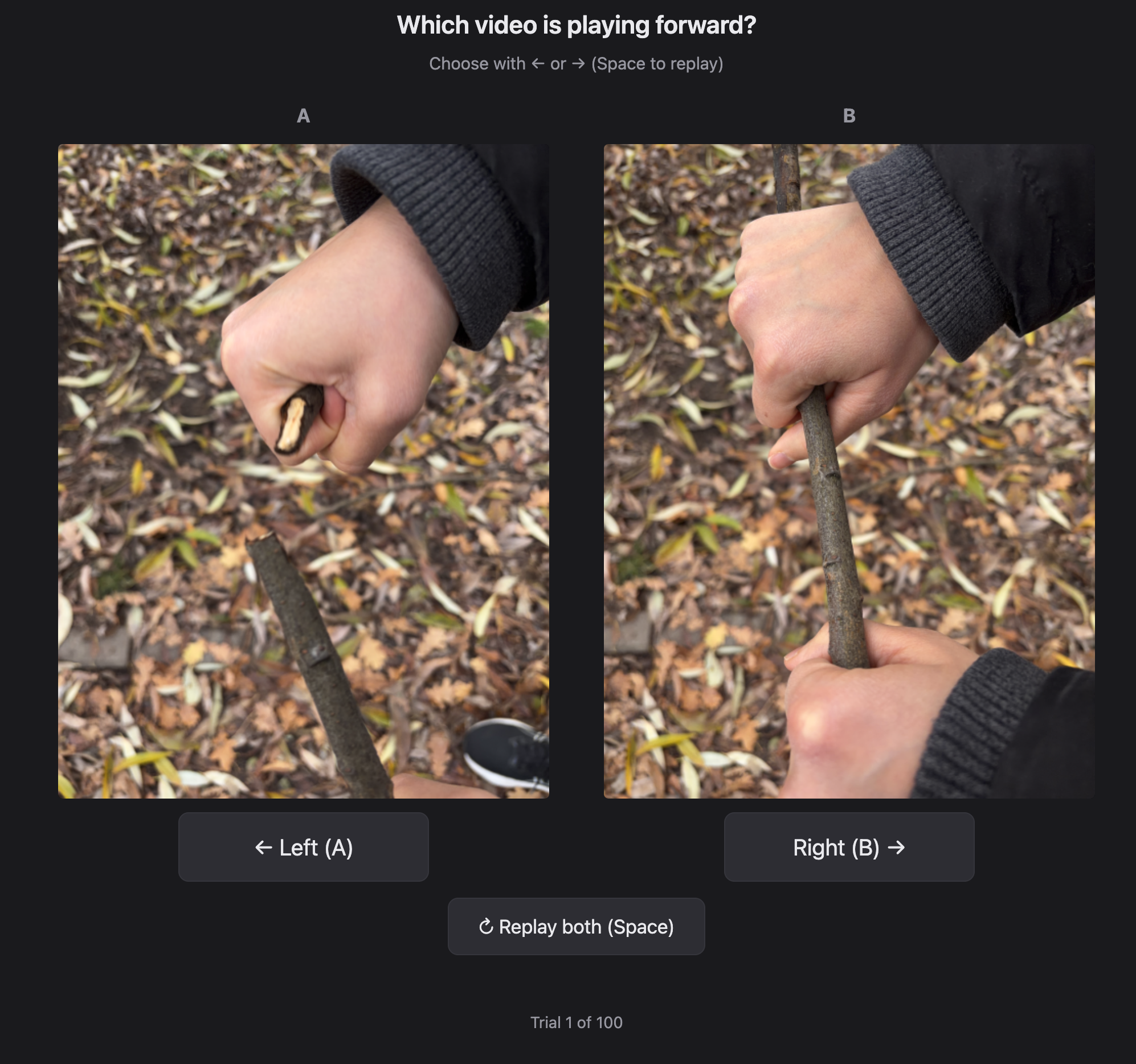}
\caption{An example of the user study interface.}
\label{fig:userstudy}
\end{figure}

The user studies for COCOCHAOS and AoT-CF follow the same experimental setup, differing only in the videos presented to participants. Both studies use a two-alternative forced-choice (2AFC) task in which participants are shown the forward and backward versions of the same video and asked to identify which one is playing forward (“Which video is playing forward?”). The two versions of each video are played simultaneously. Participants are given unlimited time to respond and may replay the videos as needed, with both versions replayed simultaneously. Participants can make their selection only after both videos have finished playing. For each participant, the forward version appears on the left for half of the videos and on the right for the other half, with the side randomly assigned such that no more than four consecutive videos have the forward version on the same side. Participants are paired using mirrored assignments: for every video, the side displaying the forward version for one participant is reversed for the other, so that sides remain balanced across videos per-user. At the beginning of the study, participants complete five practice trials selected from AoT-PPB~\citep{matta-etal-2026-way}, receiving feedback on the correctness of each response. No feedback is provided during the main study. To reduce fatigue, participants are given designated breaks after every 25 clips. The instructions given to participants can be seen in Figure~\ref{fig:userstudy_instructions} and an example of the main interface can be see in Figure~\ref{fig:userstudy}.

Independent participants are aged 18 to 63, gender balanced, and participated voluntarily. The only background about the project they were given is what can be seen in the instructions.

Confidence intervals are estimated using a two-way bootstrap with 5,000 resamples.

\end{document}